\pdfoutput=1
\documentclass[letterpaper]{article} 
\usepackage[]{aaai24}  
\usepackage{times}  
\usepackage{helvet}  
\usepackage{courier}  
\usepackage[hyphens]{url}  
\usepackage{graphicx} 
\usepackage{natbib}  
\usepackage{caption} 
\usepackage{algorithm}
\usepackage{algorithmic}
\usepackage[utf8]{inputenc} 
\usepackage[T1]{fontenc}    
\usepackage{booktabs}       
\usepackage{amsfonts}       
\usepackage{nicefrac}       
\usepackage{microtype}      
\usepackage{xcolor}         
\usepackage{subcaption}
\usepackage{amsmath}
\usepackage{amsthm}
\usepackage{float}
\usepackage{bbding}
\usepackage[english]{babel}
\usepackage{cleveref}
\definecolor{linkorange}{HTML}{C26A27}
\newcommand{\clickableurl}[1]{%
  \ifdefined\pdfstartlink%
    \pdfstartlink attr{/Border[0 0 0]} user{/Subtype/Link/A<</Type/Action/S/URI/URI(#1)>>}%
    \textcolor{linkorange}{\url{#1}}%
    \pdfendlink%
  \else%
    \textcolor{linkorange}{\url{#1}}%
  \fi%
}

\newtheorem{definition}{Definition}

\newtheorem{proposition}{Proposition}

\usepackage{newfloat}
\usepackage{listings}
\DeclareCaptionStyle{ruled}{labelfont=normalfont,labelsep=colon,strut=off} 
\floatstyle{ruled}
\newfloat{listing}{tb}{lst}{}
\floatname{listing}{Listing}

\title{CrystalFormer: Conformal Crystal Graph Transformer \\with Robust Encoding of Periodic Invariance}
\author{
    Yingheng Wang\textsuperscript{\rm 1}\thanks{Contact: yingheng@cs.cornell.edu}, Shufeng Kong\textsuperscript{\rm 1}, John M. Gregoire\textsuperscript{\rm 2}, Carla P. Gomes\textsuperscript{\rm 1}
}
\affiliations{
    \textsuperscript{\rm 1}Department of Computer Science, Cornell University, USA\\
    \textsuperscript{\rm 2}Liquid Sunlight Alliance, California Institute of Technology, USA
}
\copyrighttext{\rule{0pt}{11.5pt}Code: \clickableurl{https://github.com/yingheng-wang/CrystalFormer}}

\usepackage{bibentry}

\begin{document}

\maketitle

\begin{abstract}
Machine learning techniques, especially in materials design, hold immense promise for predicting the properties of crystal materials and accelerating the discovery of novel crystals with desirable traits. However, crystals obey unique geometric symmetries that must be faithfully encoded in crystal representations. Although prior work has explored various graph constructions for periodic invariance, their robustness under structural perturbations remains limited. Moreover, effectively capturing 3D angular information in graph-based crystal models remains challenging. We address both challenges in this work. First, we introduce a physically weighted graph construction on the Niggli-reduced cell that robustly encodes periodic invariance, together with a conformal angle-preservation strategy: each bond angle is encoded by a learnable harmonic map on its intrinsic two-dimensional chart, regularized toward conformality by a scale-invariant discrete Dirichlet energy. Second, we propose CrystalFormer, a graph transformer that is exactly E(3)- and periodically invariant. It applies a unified identity-residual attention convolution to both the atom graph and a chemistry-weighted bond-angle line graph, and incorporates long-range periodic interactions via cell-size-normalized attention over infinite lattice sums of interatomic potentials. Evaluated across five JARVIS-DFT crystal property prediction benchmarks, CrystalFormer achieves the lowest test MAE on all five tasks, reducing prediction error by $4\%$ to $42\%$ relative to the strongest prior baselines, even with a compact 1.55M-parameter variant. Code and data are available on the project page: \clickableurl{https://yingheng-wang.com/CrystalFormer}
\end{abstract}

\section{Introduction}
Machine learning (ML) offers a powerful means to model intricate physical and chemical interactions in crystalline materials, expediting discovery for sustainable agriculture, low-carbon energy, and electronics. Crystalline materials are governed by two fundamental geometric symmetries: E(3) invariance within the primitive unit cell and periodic invariance under lattice shifts and unimodular basis redefinitions. Periodic crystal graphs are widely used to encode these geometric priors for graph neural networks (GNNs) \cite{cgcnn, gatgnn, gatv2, schnet, megnet, alignn, yan2022periodic, lin2023efficient}. However, standard radius-based multi-edge and $k$-NN constructions \cite{cgcnn, graphormer, yan2022periodic} lack robustness across diverse crystal symmetries and small experimental perturbations, Voronoi tessellations suffer from uneven coordination numbers and heavy 3D cost \cite{voronoi1908nouvelles, ruff2023connectivity}, and matrix-form complete crystal invariants \cite{widdowson2022resolving, widdowson2022average, balasingham2022compact} remain difficult to combine with chemical identities and compact neighborhoods in practice.

A second major challenge is capturing 3D bond-angle geometry together with long-range periodicity in a unified architecture. \citet{alignn} introduce a bond-angle line graph (ALIGNN) that yields substantial accuracy gains over distance-only crystal GNNs, but represents each angle only through a fixed cosine basis expansion. Conversely, \citet{yan2022periodic} incorporate spherical Bessel functions (SBF) and spherical harmonics into a periodic graph transformer, yet observe limited gains in practice, while \citet{lin2023efficient} model infinite lattice sums of pairwise potentials without explicit bond-angle message passing.

This work develops an end-to-end geometric framework that addresses representation robustness, angular fidelity, and multiscale interaction modeling cohesively. \textbf{Our contributions} are fourfold.
First, we introduce a deterministic, physically weighted graph construction on the Niggli-reduced cell that preserves exact periodic invariance and local topology under small perturbations while achieving low degree variability and $9.8\times$ lower construction time than Voronoi tessellation.
Second, we design a conformally regularized angular representation based on a learnable harmonic map over the intrinsic 2D chart of each bond-angle triangle, guided by a scale-invariant discrete Dirichlet energy that vanishes if and only if the map is conformal.
Third, we propose CrystalFormer, an exactly E(3)- and periodically invariant graph transformer combining a unified identity-residual attention convolution over both the atom graph and a chemistry-weighted bond-angle line graph~\cite{alignn} with a cell-size-normalized long-range potential attention track over infinite lattice sums~\cite{lin2023efficient}.
Fourth, we present a comprehensive evaluation on five JARVIS-DFT tasks~\cite{choudhary2020joint}, achieving state-of-the-art test MAE across all five benchmarks ($4\%$--$42\%$ lower error than the strongest prior baselines, including with a compact 1.55M-parameter variant) alongside systematic component ablations, geometric analyses, and V100 efficiency benchmarks.

\section{Preliminaries}

\begin{figure*}[t]
    \centering
    \includegraphics[width=\textwidth]{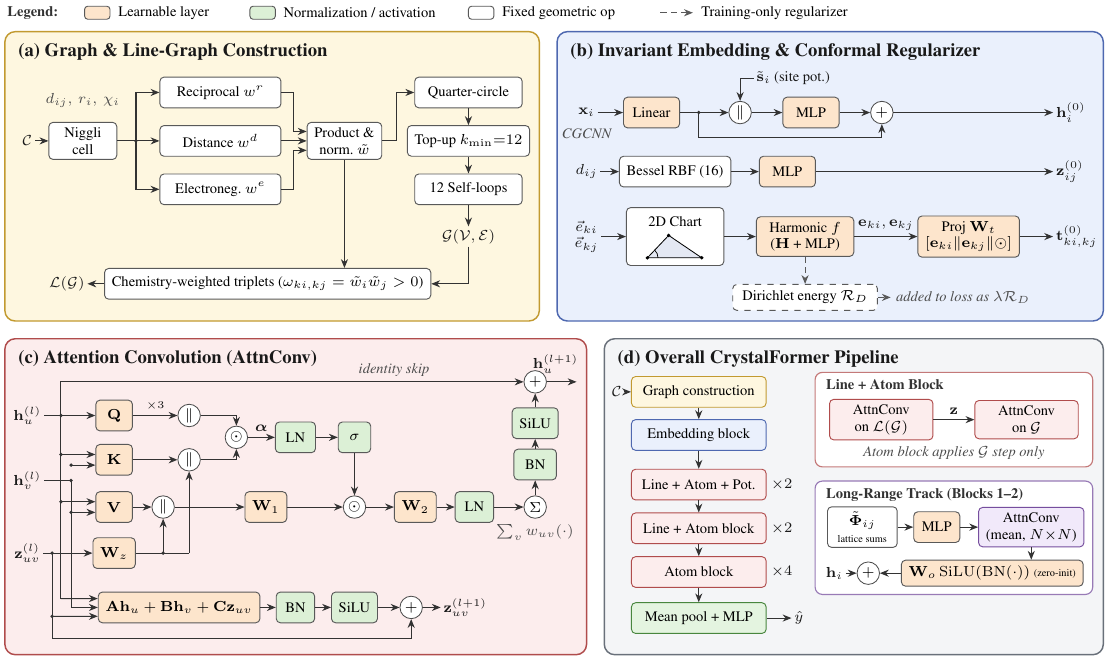}
    \caption{Architecture overview of CrystalFormer. (a) Deterministic Niggli-reduced graph $\mathcal{G}$ and chemistry-weighted line graph $\mathcal{L}(\mathcal{G})$. (b) Invariant atom, bond, and harmonic-chart triplet embeddings with the training-only Dirichlet regularizer $\mathcal{R}_D$. (c) Unified identity-residual attention convolution (\texttt{AttnConv}) shared in form across $\mathcal{L}(\mathcal{G})$ and $\mathcal{G}$. (d) Full 8-block pipeline combining four line-graph blocks, four atom-graph blocks, a cell-size-normalized long-range potential track after blocks 1--2, and mean-pool readout.}
    \label{fig:pipe}
\end{figure*}

\subsection{Crystal Structures and Graphs}
A crystal is an infinite periodic arrangement of atoms generated by a Bravais lattice $\mathcal{L}$ and an atomic basis $\mathcal{B}$ within a primitive cell $\mathcal{P}$:
\begin{equation}
    \mathcal{L} = \{ \mathbf{T} = n_1 \mathbf{l}_1 + n_2 \mathbf{l}_2 + n_3 \mathbf{l}_3 \mid (n_1, n_2, n_3) \in \mathbb{Z}^3 \},
\end{equation}
\begin{equation}
    \mathcal{C} = \{ (\alpha, \mathbf{p}_\alpha^i(\mathbf{T})) \mid \mathbf{T} \in \mathcal{L},\; (\alpha, \mathbf{r}_\alpha^i) \in \mathcal{B} \},
\end{equation}
where $\mathbf{l}_1, \mathbf{l}_2, \mathbf{l}_3 \in \mathbb{R}^3$ are non-coplanar lattice vectors, $\mathcal{B} = \{(\alpha, \mathbf{r}_\alpha^i)\}_{i=1}^{N}$ specifies the $N$ basis atoms of species $\alpha \in \mathcal{A}$ at positions $\mathbf{r}_\alpha^i \in \mathbb{R}^3$, and $\mathbf{p}_\alpha^i(\mathbf{T}) = \mathbf{r}_\alpha^i + \mathbf{T}$. A periodic crystal graph $\mathcal{G}(\mathcal{V}, \mathcal{E})$ places vertices at atomic sites $\mathcal{V} = \{v_\alpha^i(\mathbf{T}) \mid (\alpha, \mathbf{p}_\alpha^i(\mathbf{T})) \in \mathcal{C}\}$ and constructs edges via either a radius-based \emph{multi-edge} rule ($\|\mathbf{p}_\alpha^i(\mathbf{T}) - \mathbf{p}_\beta^j(\mathbf{T}')\|_2 \leq R$) or a \emph{$k$-NN} rule ($v_\beta^j(\mathbf{T}') \in \mathcal{N}^k(v_\alpha^i(\mathbf{T}))$).

\subsection{Physical Symmetries of Crystals}
\begin{definition}[E(3) Invariance]
    A function $f: \mathcal{C} \to \mathcal{X}$ is E(3)-invariant with respect to the primitive cell iff $\forall \mathbf{g} \in \text{E}(3)$, $f(\mathcal{C}') = f(\mathcal{C})$, where $\mathcal{C}' = \{(\alpha, \mathbf{g} \circ \mathbf{p}_\alpha^i(\mathbf{T})) \mid \mathbf{T} \in \mathcal{L}, (\alpha, \mathbf{r}_\alpha^i) \in \mathcal{B}\}$.
\end{definition}
\begin{definition}[Periodic Invariance]
    An E(3)-invariant function $f: \mathcal{P} \to \mathcal{X}$ is periodically invariant iff $f(\mathcal{P}) = f(\mathcal{P}')$ for every unimodular integer change of lattice basis $\mathbf{\Lambda} \in \mathbb{Z}^{3 \times 3}$ ($\det \mathbf{\Lambda} = \pm 1$) and origin shift $\mathbf{o} \in \mathbb{R}^3$, where atomic fractional coordinates transform as $\mathbf{\Lambda}\mathbf{r}_\alpha^i + \mathbf{o}$ modulo the lattice and the basis transforms as $(\mathbf{l}_1, \mathbf{l}_2, \mathbf{l}_3) \mapsto (\mathbf{l}_1, \mathbf{l}_2, \mathbf{l}_3)\mathbf{\Lambda}^{-1}$.
\end{definition}

\section{Robust Encoding for Periodic Invariance}\label{sec:enc}

\subsection{Limitations of Existing Graph Constructions}
\begin{figure*}[t]
    \centering
    \includegraphics[width=\textwidth]{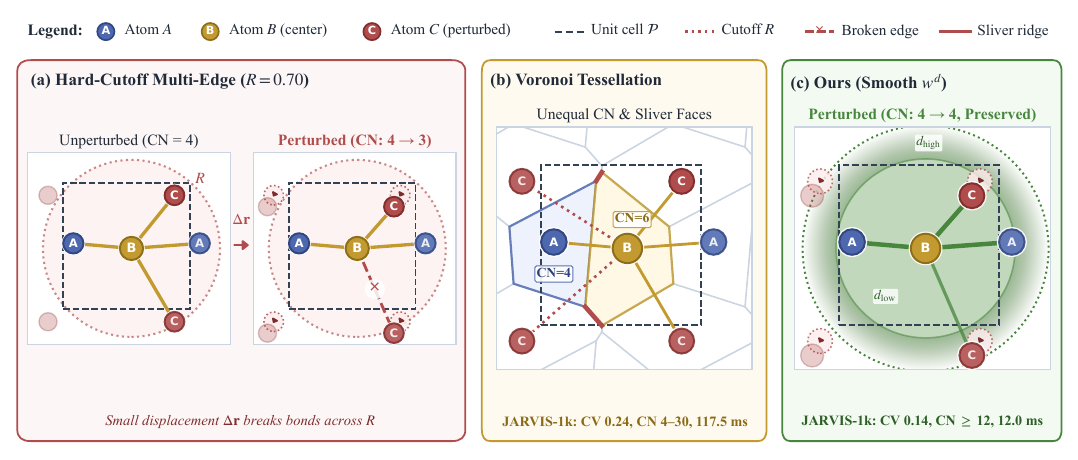}
    \caption{Comparison of periodic crystal graph constructions on an identical 2D ternary crystal. (a) Hard-cutoff multi-edge ($R{=}0.70$): a small displacement $\Delta\mathbf{r}$ of species $C$ pushes a neighbor across the sharp boundary $R$, breaking a bond ($\times$, CN $4 \to 3$). (b) Exact Voronoi tessellation: distinct sites inside the same cell receive markedly different coordination numbers (CN $= 4$ vs.\ $6$), and tiny sliver ridges connect distant non-bonded atoms (JARVIS-1k: degree CV $0.24$, CN $4$--$30$, $117.5$~ms/structure). (c) Our physically weighted construction under the exact same perturbation $\Delta\mathbf{r}$: the smooth chemical-shell decay $w^d$ from $d_{\text{low}}$ to $d_{\text{high}}$ avoids sharp step discontinuities and excludes distant sliver neighbors, preserving local topology (CN $4 \to 4$, with JARVIS-1k degree CV $0.14$, CN $\geq 12$, and $12.0$~ms/structure).}
    \label{fig:graph_cmp}
\end{figure*}

Existing periodic graph builders exhibit three structural weaknesses (\Cref{fig:graph_cmp}). First, strict $k$-NN graphs~\cite{graphormer, yan2022periodic, lin2023efficient} break distance ties arbitrarily at the $k^{th}$ nearest neighbor. In symmetric crystals where multiple equidistant neighbors carry distinct species or bond directions, this introduces stochasticity that breaks periodic invariance. Second, hard-cutoff multi-edge graphs~\cite{cgcnn, alignn} are sensitive to the small atomic-position deviations common in experimental crystallography~\cite{ackland2006applications}: as shown in \Cref{fig:graph_cmp}a, a modest displacement $\Delta\mathbf{r}$ pushes an atom across the sharp cutoff boundary $R$ and drops an edge discontinuously, regardless of how $R$ is tuned. Third, parameter-free Voronoi tessellations~\cite{voronoi1908nouvelles} eliminate the hard cutoff but create wide coordination-number disparities across sites and introduce non-local neighbors across tiny sliver ridges (\Cref{fig:graph_cmp}b, \citealp{ruff2023connectivity}), while incurring steep 3D geometric overhead~\cite{vassiliades2017using}. Including all distance ties via $d_j(i) \leq d_{k\text{-min}}(i)$ restores determinism, but it ignores chemical bonding scales. We therefore combine canonical lattice reduction with smooth, chemistry-aware neighbor weighting and tie-preserving selection (\Cref{fig:graph_cmp}c).

\subsection{Proposed Graph Construction Method}
We first transform the unit cell to its canonical Niggli-reduced form~\citep{krivy1976unified} so that every downstream geometric quantity depends solely on the underlying crystal and never on the arbitrary choice of lattice basis. Let $d_j(i) = \|\mathbf{p}_\alpha^i(\mathbf{T}) - \mathbf{p}_\beta^j(\mathbf{T}')\|_2$, with $d_{\min}(i)$ and $d_{k\text{-min}}(i)$ denoting the nearest and $k^{th}$ nearest neighbor distances from atom $i$. Following \citet{pan2021benchmarking}, we score every periodic candidate neighbor within $(1 + \delta)\, d_{k_{\max}\text{-min}}(i)$ ($k_{\max}=14, \delta=0.1$) using three physical factors—a reciprocal distance weight $w_j^r$, a smooth chemical-shell cutoff $w_j^d$, and an electronegativity weight $w_j^e$:
\begin{align}
    w_j^r(i) &= \frac{d_{\min}(i)}{d_j(i)}, \qquad
    w_j^e(i) = 1 + \lambda \sqrt{\frac{|\chi(i) - \chi(j)|}{3.3}}, \label{eq:wre} \\
    w_j^d(i) &=
    \begin{cases}
        1, & d_j(i) \leq d_{\text{low}}, \\
        \sqrt{\cos\frac{\pi(d_j(i) - d_{\text{low}})}{2(d_{\text{high}} - d_{\text{low}})}}, & d_{\text{low}} < d_j(i) < d_{\text{high}}, \\
        0, & \text{otherwise},
    \end{cases} \label{eq:wd}
\end{align}
where $r(\cdot)$ and $\chi(\cdot)$ denote the covalent radius and Pauling electronegativity, $d_{\text{low}} = \max(r(i)+r(j)+\Delta_{\text{low}}, d_{\min}(i))$, and $d_{\text{high}} = d_{\text{low}} + \Delta_{\text{high}} - \Delta_{\text{low}}$. Unlike a hard radius step, $w_j^d(i)$ equals $1$ within the inner covalent shell and decays continuously to $0$ across $(d_{\text{low}}, d_{\text{high}})$ (\Cref{fig:graph_cmp}c), preventing abrupt edge drops under small atomic displacements while filtering out distant non-bonded neighbors.

We form normalized combined weights $\tilde{w}_j(i) = w_j(i)/\max_{j'} w_{j'}(i)$ with $w_j(i) = w_j^r(i)\,w_j^d(i)\,w_j^e(i)$ and sort the distinct weight levels $1 \geq w_{(1)} > \cdots > w_{(B)} > 0$ ($w_{(B+1)} = 0$). Each threshold $w_{(b)}$ defines a tie-preserving candidate set $\{j \mid \tilde{w}_j(i) \geq w_{(b)}\}$ scored by the deterministic quarter-circle area $\frac{4}{\pi}\int_{w_{(b+1)}}^{w_{(b)}}\sqrt{1-x^2}\,dx$~\cite{pan2021benchmarking}, selecting the highest-scoring neighborhood in $[k_{\min}, k_{\max}] = [12, 14]$. If fewer than $k_{\min} = 12$ neighbors are selected, we deterministically top up with the nearest remaining candidates (including all distance ties). Finally, to explicitly encode lattice periodicity~\cite{yan2022periodic}, we symmetrize all edges and add 12 periodic self-loops per atom along $\pm\mathbf{l}_1, \pm\mathbf{l}_2, \pm\mathbf{l}_3, \pm(\mathbf{l}_2+\mathbf{l}_3), \pm(\mathbf{l}_1+\mathbf{l}_3), \pm(\mathbf{l}_1+\mathbf{l}_2)$ of the Niggli-reduced cell. Tie-breaking constants and corpus-level degree and triplet statistics are detailed in Appendix~B.

\section{Preserving Implicit Angular Information}
Although relative edge vectors $\vec{e}_{ki}, \vec{e}_{kj}$ implicitly determine every bond angle $\angle ikj$ via $\cos\angle ikj = \vec{e}_{ki}\cdot\vec{e}_{kj}/(\|\vec{e}_{ki}\|\|\vec{e}_{kj}\|)$, deep message-passing networks operating on scalar distances alone can distort or attenuate local angular geometry across layers. In differential geometry, \emph{conformal maps} preserve local angles and length ratios and arise as minimizers of the 2D Dirichlet energy $E_D(u) = \frac{1}{2}\int_\Omega \|\nabla u\|^2\,dV$~\cite{nehari2012conformal, schinzinger2012conformal, wu2020computing}. Rather than applying an approximate Dirichlet penalty on the full 3D crystal graph, we apply conformal mapping theory directly where it is exact: on the intrinsic 2D Euclidean chart of each bond-angle triangle.

\paragraph{Intrinsic Chart and Harmonic Map}
For an ordered pair of distinct edges $\vec{e}_{ki}, \vec{e}_{kj}$ sharing source vertex $v_k$, we embed triangle $(v_k, v_i, v_j)$ in $\mathbb{R}^2$ up to isometry:
\begin{equation}\label{eq:chart}
\begin{aligned}
    \mathbf{c}_k &= (0, 0), \qquad \mathbf{c}_i = \|\vec{e}_{ki}\|\,(1, 0), \\
    \mathbf{c}_j &= \|\vec{e}_{kj}\|\,(\cos\angle ikj, \sin\angle ikj).
\end{aligned}
\end{equation}
A shared learnable map $f: \mathbb{R}^2 \to \mathbb{R}^d$ (linear map $\mathbf{H}$ plus bias-free two-layer MLP) embeds the chart into feature space, producing strictly E(3)-invariant edge images:
\begin{equation}\label{eq:harm}
    \mathbf{e}_{ki} = f(\mathbf{c}_i) - f(\mathbf{c}_k), \qquad \mathbf{e}_{kj} = f(\mathbf{c}_j) - f(\mathbf{c}_k).
\end{equation}

\paragraph{Discrete Dirichlet Conformal Regularizer}
Let $f_T$ be the unique affine map agreeing with $f$ on triangle $T = (\mathbf{c}_k, \mathbf{c}_i, \mathbf{c}_j)$. Its discrete Dirichlet energy is
\begin{equation}\label{eq:dir}
\begin{aligned}
    E_{D,T} = \frac{1}{4}\Big( &\cot\angle ikj\,\|\mathbf{e}_{kj} - \mathbf{e}_{ki}\|^2 \\
    + &\cot\angle kij\,\|\mathbf{e}_{kj}\|^2 + \cot\angle kji\,\|\mathbf{e}_{ki}\|^2 \Big),
\end{aligned}
\end{equation}
and the area of its image triangle~\cite{eck1995multiresolution} is $A_T = \frac{1}{2}(\|\mathbf{e}_{ki}\|^2\|\mathbf{e}_{kj}\|^2 - (\mathbf{e}_{ki}\cdot\mathbf{e}_{kj})^2)^{1/2}$.

\begin{proposition}[Conformal Optimality and Scale Invariance]\label{prop:conf}
For every non-degenerate intrinsic chart triangle $T$ with domain area $A_{\text{dom}} > 0$ and affine interpolant $f_T$ having Jacobian singular values $\sigma_1 \geq \sigma_2 \geq 0$,
\begin{equation}
    E_{D,T} - A_T = \tfrac{1}{2}(\sigma_1 - \sigma_2)^2 A_{\text{dom}} \geq 0,
\end{equation}
with equality if and only if $f_T$ is conformal ($\sigma_1 = \sigma_2$). Moreover, the normalized distortion $1 - A_T / E_{D,T} = (\sigma_1 - \sigma_2)^2 / (\sigma_1^2 + \sigma_2^2) \in [0, 1]$ is strictly invariant under global rescaling $f \mapsto \gamma f$ ($\gamma > 0$), preventing trivial collapse to a constant map.
\end{proposition}
(Proof in Appendix~A.) Averaging the normalized distortion over non-collinear triplets ($\sin\angle ikj > 10^{-3}$) in a batch with triplet weights $\omega_T$ yields the training regularizer
\begin{equation}\label{eq:reg}
    \mathcal{R}_D = \frac{\sum_{T \in \mathcal{T}} \omega_T \left( 1 - A_T / E_{D,T} \right)}{\sum_{T \in \mathcal{T}} \omega_T} \in [0, 1],
\end{equation}
added to the task loss with weight $\lambda = 0.1$ during training and omitted at inference.

\paragraph{Chemistry-Weighted Triplets}
Rather than capping triplets by an arbitrary rank cutoff ($k$ shortest bonds), we reuse the normalized physical neighbor weights $\tilde{w}$ from our graph construction to define continuous triplet weights:
\begin{equation}\label{eq:tripw}
    \omega_{ki,kj} = \tilde{w}_i(k)\,\tilde{w}_j(k).
\end{equation}
All ordered distinct pairs at $v_k$ with $\omega_{ki,kj} > 0$ (bonds within the chemical first shell $d < d_{\text{high}}$) form the edges of the bond-angle line graph $\mathcal{L}(\mathcal{G})$. Because $w^d$ decays smoothly to zero at $d_{\text{high}}$, triplets fade continuously without rank discontinuities while reducing the average triplet count on JARVIS-DFT by $38\%$ compared to a cap-12 rule (Appendix~B).

\section{CrystalFormer}
CrystalFormer (\Cref{fig:pipe}) brings together our Niggli-reduced graph construction and conformally regularized harmonic chart features within a unified multiscale graph transformer. It comprises three coupled architectural building blocks: (i) a chemistry-weighted bond-angle line graph~\citep{alignn}, (ii) a unified identity-residual attention convolution (\texttt{AttnConv}) shared in form across both $\mathcal{L}(\mathcal{G})$ and $\mathcal{G}$, and (iii) a cell-size-normalized long-range potential attention track over infinite lattice sums~\citep{lin2023efficient}. To examine accuracy--efficiency trade-offs, we study two model widths: a compact CrystalFormer-S ($d = 76$, 1.55M parameters) and a full-width CrystalFormer-L ($d = 128$, 4.35M parameters).

\begin{figure*}[t]
    \centering
    \includegraphics[width=0.96\textwidth]{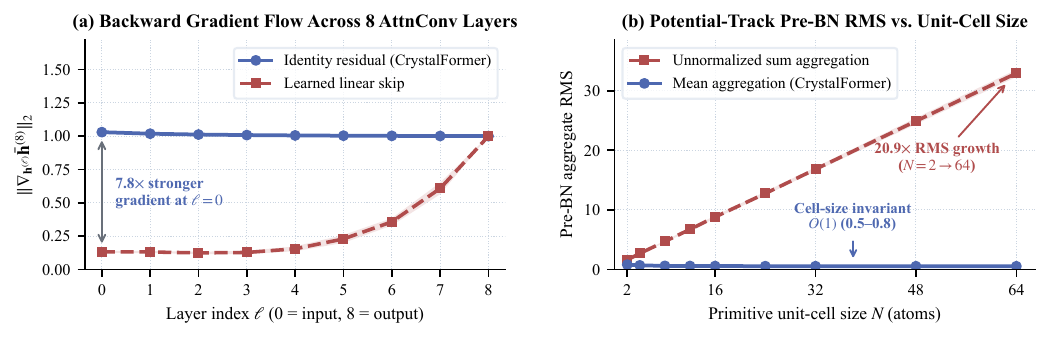}
    \caption{Gradient-flow and unit-cell scaling properties of CrystalFormer's architectural choices (mean $\pm$ std over 20 random trials, $d{=}76$). (a) Identity residuals in \texttt{AttnConv} (\Cref{eq:upd}) maintain uniform backward gradient norms across 8 layers, delivering a $7.8\times$ stronger gradient signal at layer 0 than learned linear skip projections ($1.030$ vs.\ $0.131$). (b) Mean aggregation in the $N \times N$ complete-graph potential track keeps pre-BN aggregate RMS bounded at $O(1)$ across unit-cell sizes $N \in [2, 64]$, whereas unnormalized summation scales by $20.9\times$.}
    \label{fig:diag}
\end{figure*}

\paragraph{Embedding Block}
Atoms are initialized from 92-dimensional CGCNN chemical descriptors~\citep{cgcnn} projected to $\mathbf{h}_i^{(0)} \in \mathbb{R}^d$. Bond distances $d_{ij}$ are expanded into $\mathbf{z}_{ij}^{(0)} \in \mathbb{R}^d$ via 16 learnable radial Bessel functions~\citep{gasteiger2020directional} followed by a 2-layer SiLU MLP. Each bond-angle triplet receives an initial feature from the harmonic edge images (\Cref{eq:harm}):
\begin{equation}\label{eq:tfeat}
    \mathbf{t}_{ki,kj}^{(0)} = \mathbf{W}_t \left( \mathbf{e}_{ki} \,\|\, \mathbf{e}_{kj} \,\|\, \mathbf{e}_{ki} \odot \mathbf{e}_{kj} \right),
\end{equation}
where $\|$ denotes concatenation and $\odot$ element-wise product.

\paragraph{Attention Convolution (\texttt{AttnConv})}
For a generic graph with node states $\mathbf{h}_u$ and edge states $\mathbf{z}_{uv}$ (instantiated with distinct parameters on $\mathcal{G}$ and $\mathcal{L}(\mathcal{G})$), we form triple-concatenated queries, keys, and values capturing self, neighbor, and edge interactions jointly:
\begin{equation}\label{eq:qkv}
\begin{aligned}
    \mathbf{q}_{uv}^{(l)} &= \left( \mathbf{Q}^{(l)}\mathbf{h}_u^{(l)} \,\|\, \mathbf{Q}^{(l)}\mathbf{h}_u^{(l)} \,\|\, \mathbf{Q}^{(l)}\mathbf{h}_u^{(l)} \right), \\
    \mathbf{k}_{uv}^{(l)} &= \left( \mathbf{K}^{(l)}\mathbf{h}_u^{(l)} \,\|\, \mathbf{K}^{(l)}\mathbf{h}_v^{(l)} \,\|\, \mathbf{W}_z^{(l)}\mathbf{z}_{uv}^{(l)} \right), \\
    \mathbf{v}_{uv}^{(l)} &= \left( \mathbf{V}^{(l)}\mathbf{h}_u^{(l)} \,\|\, \mathbf{V}^{(l)}\mathbf{h}_v^{(l)} \,\|\, \mathbf{W}_z^{(l)}\mathbf{z}_{uv}^{(l)} \right).
\end{aligned}
\end{equation}
Attention gates and edge-conditioned messages are computed over four heads ($d_{\mathbf{k}} = 3d/4$ per head) as
\begin{equation}\label{eq:msg}
\begin{aligned}
    \boldsymbol{\alpha}_{uv}^{(l)} &= \frac{\mathbf{q}_{uv}^{(l)} \odot \mathbf{k}_{uv}^{(l)}}{\sqrt{d_{\mathbf{k}}}}, \\
    \mathbf{m}_{uv}^{(l)} &= \mathbf{W}_1^{(l)} \mathbf{v}_{uv}^{(l)} \odot \sigma \!\left( f_{LN} \!\left( \boldsymbol{\alpha}_{uv}^{(l)} \right) \right),
\end{aligned}
\end{equation}
followed by weighted aggregation, an identity-residual node update, and an edge-state update:
\begin{equation}\label{eq:upd}
\begin{aligned}
    \mathbf{m}_u^{(l)} &= \sum\nolimits_{v \in \mathcal{N}_u} w_{uv}\, f_{LN} \!\left( \mathbf{W}_2^{(l)} \mathbf{m}_{uv}^{(l)} \right), \\
    \mathbf{h}_u^{(l+1)} &= \mathbf{h}_u^{(l)} + \text{SiLU} \!\left( f_{BN} \!\left( \mathbf{m}_u^{(l)} \right) \right), \\
    \mathbf{z}_{uv}^{(l+1)} &= \mathbf{z}_{uv}^{(l)} + \text{SiLU}\big( f_{BN}\big( \mathbf{A}^{(l)}\mathbf{h}_u^{(l)} \\
    &\qquad + \mathbf{B}^{(l)}\mathbf{h}_v^{(l)} + \mathbf{C}^{(l)}\mathbf{z}_{uv}^{(l)} \big) \big),
\end{aligned}
\end{equation}
where $w_{uv}$ is the smooth cosine envelope $\frac{1}{2}(\cos(\pi d_{uv}/c)+1)\,\mathbb{I}[d_{uv}<c]$ ($c = 8$\,\AA) on $\mathcal{G}$ and the chemistry-weighted triplet weight $\omega_{ki,kj}$ (\Cref{eq:tripw}) on $\mathcal{L}(\mathcal{G})$. Passing $\mathbf{h}_u^{(l)}$ through an identity residual rather than a learned linear projection $\mathbf{W}_s^{(l)}\mathbf{h}_u^{(l)}$ avoids compounding random matrix contractions $\prod_l (\mathbf{W}_s^{(l)})^\top$ during backpropagation, maintaining $7.8\times$ stronger gradient signal at layer 0 across eight blocks (\Cref{fig:diag}a).

\paragraph{Block Schedule, Long-Range Track, and Readout}
CrystalFormer stacks four line-graph blocks—each updating bond representations via \texttt{AttnConv} on $\mathcal{L}(\mathcal{G})$ followed by atom representations via \texttt{AttnConv} on $\mathcal{G}$—and four subsequent atom-graph blocks. To capture long-range periodic electrostatics and dispersion beyond local cutoffs, we compute the infinite lattice sums of Coulomb ($1/r$), London dispersion ($1/r^6$), and Pauli repulsion ($e^{-\alpha r}$) potentials $\boldsymbol{\Phi}_{ij} \in \mathbb{R}^3$ over all $N \times N$ atom pairs in the primitive cell~\citep{lin2023efficient}, transformed via signed-log, winsorization, and training-set standardization into $\tilde{\boldsymbol{\Phi}}_{ij}$ and site sums $\tilde{\mathbf{s}}_i$ (Appendix~B). Site potentials refine the initial atom embeddings via a zero-initialized residual MLP, $\mathbf{h}_i^{(0)} \leftarrow \mathbf{h}_i^{(0)} + \text{MLP}(\mathbf{h}_i^{(0)} \,\|\, \tilde{\mathbf{s}}_i)$. After each of the first two blocks, we apply \texttt{AttnConv} (\Cref{eq:qkv,eq:msg}) on the $N \times N$ complete cell graph with edge features $\boldsymbol{\phi}_{ij} = \text{MLP}(\tilde{\boldsymbol{\Phi}}_{ij})$ and \emph{mean aggregation} $\mathbf{m}_i = \frac{1}{N}\sum_{j=1}^{N} f_{LN}(\mathbf{W}_2 \mathbf{m}_{ij})$, adding a zero-initialized residual $\mathbf{h}_i \leftarrow \mathbf{h}_i + \mathbf{W}_o\,\text{SiLU}(f_{BN}(\mathbf{m}_i))$. Because each pairwise message is normalized by $f_{LN}$ to $O(1)$ norm, averaging over the $N$ basis atoms ensures consistent activation scale across primitive cells of vastly different sizes, avoiding the $20.9\times$ pre-BN RMS growth from $N{=}2$ to $N{=}64$ that arises under unnormalized summation (\Cref{fig:diag}b). Finally, crystal-level properties are predicted by mean-pooling atom embeddings followed by a 2-layer SiLU MLP.

\begin{proposition}[Exact Geometric Invariance]\label{prop:inv}
CrystalFormer defines a function $F(\mathcal{P})$ that is strictly E(3)-invariant with respect to the primitive cell, strictly periodically invariant (Definitions~1 and~2), and invariant to permutations of the basis atoms.
\end{proposition}
The stage-by-stage proof and float64 numerical verification across seven prototype crystals under simultaneous 3D rotation, reflection, origin shift, unimodular basis change, and atom permutation (maximum discrepancy $2.44 \times 10^{-15}$) appear in Appendix~A.

\newcommand{\pmsd}[1]{{\scriptsize$\pm$#1}}
\begin{table*}[t]
  \centering
  \small\setlength{\tabcolsep}{4.2pt}
  \begin{tabular}{lcccccc}
    \toprule
    & & Bandgap~(OPT) & Bandgap~(MBJ) & Total Energy & Formation Energy & Ehull \\
    \cmidrule(r){3-7}
    Method & Params & eV & eV & eV/atom & eV/atom & eV \\
    \midrule
    CGCNN~\shortcite{cgcnn}     & 0.08M & 0.20  & 0.41 & 0.078 & 0.063 & 0.17  \\
    SchNet~\shortcite{schnet}   & 0.46M & 0.19  & 0.43 & 0.047 & 0.045 & 0.14  \\
    MEGNet~\shortcite{megnet}   & 0.17M & 0.15 & 0.34 & 0.058 & 0.047 & 0.08 \\
    GATGNN~\shortcite{gatgnn}   & 0.13M & 0.17  & 0.51 & 0.056 & 0.047 & 0.12  \\
    \midrule
    ALIGNN~\shortcite{alignn}           & 4.03M & 0.1241 & 0.3342 & 0.0311 & 0.0305 & 0.0667 \\
    Matformer~\shortcite{yan2022periodic} & 2.88M & 0.1392 & 0.3080 & 0.0357 & 0.0321 & 0.0670 \\
    PotNet~\shortcite{lin2023efficient} & 1.75M & 0.1216 & 0.2883 & 0.0296 & 0.0283 & 0.0558 \\
    \midrule
    \textbf{CrystalFormer-S} & 1.55M & \textbf{0.1162}\pmsd{0.0023} & \textbf{0.2688}\pmsd{0.0128} & \underline{0.0276}\pmsd{0.0004} & \underline{0.0271}\pmsd{0.0001} & \underline{0.0341}\pmsd{0.0002} \\
    \textbf{CrystalFormer-L} & 4.35M & \underline{0.1180}\pmsd{0.0018} & \underline{0.2690}\pmsd{0.0048} & \textbf{0.0274}\pmsd{0.0002} & \textbf{0.0269}\pmsd{0.0001} & \textbf{0.0322}\pmsd{0.0010} \\
    \bottomrule
  \end{tabular}
  \caption{Test MAE ($\downarrow$) on the five JARVIS-DFT tasks using the splits of \citet{yan2022periodic}. Models above the first rule show published results. Models below are evaluated on the exact same split using their official implementations (four decimal places), with CrystalFormer reporting mean $\pm$ sample std over three seeds. Params lists trainable parameters of each model's released default configuration (full reproduction details in Appendix~C). Best in bold, second best underlined.}
  \label{jarvis-table}
\end{table*}

\begin{figure*}[t]
    \centering
    \includegraphics[width=0.96\textwidth]{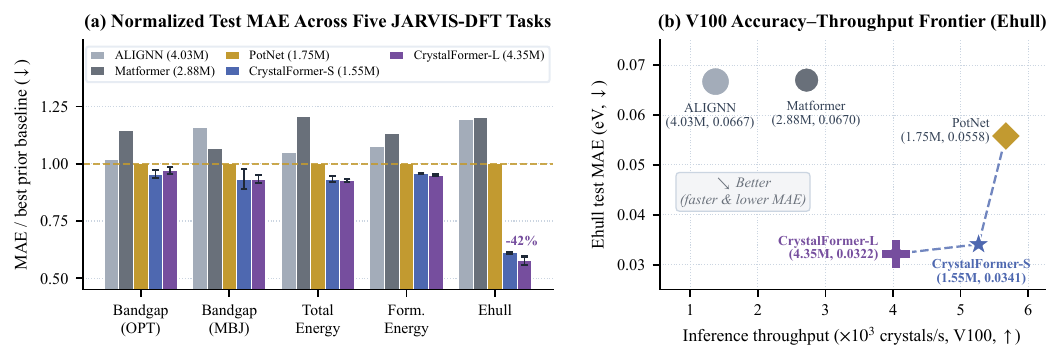}
    \caption{Performance and efficiency summary on JARVIS-DFT. (a) Test MAE of modern crystal models normalized to the strongest prior baseline on each task (lower is better, with error bars showing three-seed std for CrystalFormer). Both CrystalFormer-S (1.55M) and CrystalFormer-L (4.35M) improve upon all prior models across all five properties, cutting Ehull error by $42\%$. (b) V100 accuracy--throughput Pareto frontier on Ehull (inference throughput from \Cref{tab:modeff}, marker area scaled by parameter count): both CrystalFormer-S and CrystalFormer-L lie strictly on the frontier.}
    \label{fig:overview}
\end{figure*}

\begin{table*}[t]
  \centering
  \small\setlength{\tabcolsep}{3.8pt}
  \begin{tabular}{lcccccc}
    \toprule
    & & Bandgap~(OPT) & Bandgap~(MBJ) & Total Energy & Formation Energy & Ehull \\
    \cmidrule(r){3-7}
    Variant & Params & eV & eV & eV/atom & eV/atom & eV \\
    \midrule
    \textbf{CrystalFormer-L} & 4.35M & 0.1180\pmsd{0.0018} & 0.2690\pmsd{0.0048} & 0.0274\pmsd{0.0002} & 0.0269\pmsd{0.0001} & 0.0322\pmsd{0.0010} \\
    \quad linear skip \& sum pot.\ aggr. & 4.65M & 0.1235\pmsd{0.0008} & 0.2871\pmsd{0.0063} & 0.0299\pmsd{0.0006} & 0.0291\pmsd{0.0004} & 0.0359\pmsd{0.0011} \\
    \qquad triplets among 12 shortest bonds & 4.65M & 0.1249\pmsd{0.0015} & 0.2975\pmsd{0.0062} & 0.0307\pmsd{0.0007} & 0.0288\pmsd{0.0005} & 0.0329\pmsd{0.0004} \\
    \qquad w/o long-range potential track & 4.07M & 0.1232\pmsd{0.0001} & 0.3001\pmsd{0.0135} & 0.0293\pmsd{0.0003} & 0.0287\pmsd{0.0003} & 0.0406\pmsd{0.0009} \\
    \qquad edge-gated conv., matched params & 4.72M & 0.1256\pmsd{0.0022} & 0.2966\pmsd{0.0045} & 0.0345\pmsd{0.0003} & 0.0331\pmsd{0.0005} & 0.0441\pmsd{0.0009} \\
    \midrule
    \textbf{CrystalFormer-S} & 1.55M & 0.1162\pmsd{0.0023} & 0.2688\pmsd{0.0128} & 0.0276\pmsd{0.0004} & 0.0271\pmsd{0.0001} & 0.0341\pmsd{0.0002} \\
    \quad linear skip \& sum pot.\ aggr. & 1.66M & 0.1244\pmsd{0.0028} & 0.2723\pmsd{0.0089} & 0.0298\pmsd{0.0007} & 0.0295\pmsd{0.0003} & 0.0379\pmsd{0.0020} \\
    \qquad triplets among 12 shortest bonds & 1.66M & 0.1198\pmsd{0.0026} & 0.2969\pmsd{0.0007} & 0.0312\pmsd{0.0006} & 0.0289\pmsd{0.0004} & 0.0387\pmsd{0.0005} \\
    \qquad w/o line graph, matched params & 1.70M & 0.1273\pmsd{0.0027} & 0.2984\pmsd{0.0051} & 0.0319\pmsd{0.0003} & 0.0307\pmsd{0.0007} & 0.0379\pmsd{0.0016} \\
    \qquad edge-gated conv., matched params & 1.68M & 0.1281\pmsd{0.0025} & 0.2929\pmsd{0.0009} & 0.0351\pmsd{0.0003} & 0.0338\pmsd{0.0003} & 0.0496\pmsd{0.0024} \\
    \bottomrule
  \end{tabular}
  \caption{Component ablations on JARVIS-DFT (test MAE, same split as \Cref{jarvis-table}, three-seed mean $\pm$ std). Indentation shows the reference variant modified by each ablation. Specifically, ``linear skip \& sum pot.\ aggr.'' replaces the identity residual (\Cref{eq:upd}) and mean potential aggregation, and doubly indented rows ablate individual components relative to that variant (single-factor controls in Appendix~D).}
  \label{tab:v3abl}
\end{table*}

\begin{table}[t]
    \centering
    \small
    \begin{tabular}{lccc}
        \toprule
         & Time ($\downarrow$) & Graph Size & Variability ($\downarrow$) \\
        \cmidrule(r){2-4}
        Methods & ms/structure & \# edges & CV of degree \\
        \midrule
        Voronoi & 117.5 & 150.3 & 0.24 \\
        \textbf{Ours} & \textbf{12.0} & 138.1 & \textbf{0.14} \\
        \bottomrule
    \end{tabular}
    \caption{Graph construction efficiency on 1,000 random JARVIS crystals (single CPU thread). Here, \# edges counts directed neighbor edges (excluding our 12 self-loops/atom), and CV of degree measures neighborhood-size variability.}
    \label{tab:eff}
\end{table}

\begin{table}[t]
    \centering
    \small\setlength{\tabcolsep}{3.5pt}
    \begin{tabular}{lcccc}
        \toprule
         & Params & MAE ($\downarrow$) & Train ($\downarrow$) & Infer ($\uparrow$) \\
        \cmidrule(r){2-5}
        Methods & & eV & s/epoch & samples/s \\
        \midrule
        ALIGNN & 4.03M & 0.3342 & 23.1 & 1,374 \\
        Matformer & 2.88M & 0.3080 & 17.7 & 2,721 \\
        PotNet & 1.75M & 0.2883 & \textbf{9.4} & \textbf{5,669} \\
        \textbf{CrystalFormer-S} & 1.55M & \textbf{0.2688} & 10.0 & 5,265 \\
        \textbf{CrystalFormer-L} & 4.35M & \underline{0.2690} & 14.2 & 4,044 \\
        \bottomrule
    \end{tabular}
    \caption{Efficiency on bandgap (MBJ) on one NVIDIA V100 (16\,GB), batch size 64. MAE is from \Cref{jarvis-table}, Train reports mean s/epoch over 14,537 crystals, and Infer reports forward throughput over 1,817 test crystals. Best in bold, second best underlined.}
    \label{tab:modeff}
\end{table}

\begin{table}[t]
    \centering
    \footnotesize\setlength{\tabcolsep}{2.0pt}
    \begin{tabular}{lccc}
        \toprule
         Graph Construction & Robustness & Edges/atom & MAE ($\downarrow$) \\
        \midrule
        Multi-edge ($R{=}4$\,\AA) & $\times$ & 28.8 & 0.2993\pmsd{0.0090} \\
        Multi-edge ($R{=}5$\,\AA) & $\times$ & 45.1 & 0.2796\pmsd{0.0068} \\
        $k$-NN ($k{=}12$) & $\times$ & 24.3 & 0.2857\pmsd{0.0059} \\
        Modified $k$-NN ($k{=}12$) & \checkmark & 24.7 & 0.2814\pmsd{0.0033} \\
        \textbf{Ours} & \checkmark & 24.3 & \textbf{0.2723}\pmsd{0.0089} \\
        \bottomrule
    \end{tabular}
    \caption{Graph-construction ablation on bandgap (MBJ) using the linear-skip / sum-aggregation CrystalFormer-S variant of \Cref{tab:v3abl} (three-seed test MAE in eV, where edges/atom include 12 self-loops). With the full CrystalFormer-S architecture, our graph reaches $0.2688 \pm 0.0128$~eV (\Cref{jarvis-table}).}
    \label{tab:abl}
\end{table}

\section{Experiments}

\subsection{Experimental Setup}
We evaluate CrystalFormer on five JARVIS-DFT~\citep{choudhary2020joint} tasks (DFT-2021.8.18 3D, 55,723 entries): OPT and MBJ bandgaps, total energy, formation energy, and energy above hull (Ehull), following the exact 80/10/10 splits of \citet{yan2022periodic, lin2023efficient} (44,578 training crystals on OPT/total/formation energy, 44,296 on Ehull, and 14,537 on MBJ). We compare against seven representative crystal models—CGCNN~\citep{cgcnn}, SchNet~\citep{schnet}, MEGNet~\citep{megnet}, GATGNN~\citep{gatgnn}, ALIGNN~\citep{alignn}, Matformer~\citep{yan2022periodic}, and PotNet~\citep{lin2023efficient}—reproducing the three strongest baselines (ALIGNN, Matformer, and PotNet) using their official implementations on our exact verified split. CrystalFormer uses a single unified AdamW + OneCycleLR recipe across all tasks (L1 loss + $0.1\,\mathcal{R}_D$, batch size 64, max LR $10^{-3}$, 300 epochs on the four 44k tasks, and 600 epochs with EMA 0.999 on the smaller MBJ task), reporting mean $\pm$ sample std over three model seeds ($\{42, 7, 123\}$) selected by validation MAE. Complete dataset statistics, hyperparameters, baseline reproduction protocols, and exact parameter breakdowns appear in Appendix~C.

\subsection{Main Results}
\Cref{jarvis-table} and \Cref{fig:overview}a show that CrystalFormer achieves the lowest test MAE across \emph{all five} JARVIS-DFT tasks, outperforming distance-only crystal GNNs (CGCNN, SchNet, MEGNet, GATGNN), explicit line-graph models (ALIGNN), periodic graph transformers (Matformer), and infinite-potential models (PotNet). Relative to the strongest prior baseline on each task, CrystalFormer reduces MAE by $42.3\%$ on Ehull ($0.0322$ vs.\ $0.0558$, CrystalFormer-L), $7.4\%$ on total energy ($0.0274$ vs.\ $0.0296$, L), $6.8\%$ on MBJ bandgap ($0.2688$ vs.\ $0.2883$ for S, while L reaches $0.2690$ with $2.7\times$ tighter seed variance), $4.9\%$ on formation energy ($0.0269$ vs.\ $0.0283$, L), and $4.4\%$ on OPT bandgap ($0.1162$ vs.\ $0.1216$, S).

These improvements stem from combining robust periodic geometry, conformal angular features, and multiscale attention rather than model size or training budget: CrystalFormer-S ($1.55\text{M}$ parameters) is smaller than ALIGNN ($4.03\text{M}$), Matformer ($2.88\text{M}$), and PotNet ($1.75\text{M}$), and trains for 300 epochs on the four large tasks, yet surpasses every prior baseline on all five tasks across every individual random seed (per-seed breakdown in Appendix~D). Scaling width from $d{=}76$ to $d{=}128$ (CrystalFormer-L, $4.35\text{M}$) further lowers error on all three thermodynamic energy tasks—most prominently on Ehull ($0.0322$ vs.\ $0.0341$)—while maintaining strong accuracy with reduced variance on both bandgaps.

\subsection{Ablation Studies}
\paragraph{Architecture Components (\Cref{tab:v3abl})}
Each core component of CrystalFormer contributes meaningfully across electronic and thermodynamic targets. First, \emph{explicit bond-angle message passing} is indispensable: removing the line graph at matched parameter count raises error by $10\%$ on MBJ ($0.2984$ vs.\ $0.2723$), $7\%$ on total energy, $4\%$ on formation energy, and $2\%$ on OPT bandgap. Second, \emph{chemistry-weighted triplets} match or outperform cap-12 rank triplets on average (improving MBJ by $4\%$--$9\%$ and total energy by $3\%$--$5\%$) while requiring $38\%$ fewer triplets per atom. Third, \emph{unified attention convolution} outperforms ALIGNN's edge-gated convolution at matched parameters on every task—by $14\%$--$31\%$ across the three energy tasks—demonstrating that the attention mechanism's advantage is architectural rather than parametric. Fourth, the \emph{long-range potential track} captures global electrostatic and dispersion physics critical for stability and electronic structure, with its removal degrading Ehull by $13\%$ and MBJ by $5\%$. Fifth, \emph{identity residuals and mean potential aggregation} are vital for deep gradient propagation and cell-size invariance (\Cref{fig:diag}): replacing them with learned linear skip projections and unnormalized summation increases parameter count ($1.55\text{M} \to 1.66\text{M}$ for S and $4.35\text{M} \to 4.65\text{M}$ for L) while degrading MAE by $5\%$--$11\%$ across tasks (single-factor controls in Appendix~D).

\paragraph{Graph Construction (\Cref{tab:abl})}
Holding architecture, triplet weighting, self-loops, and data split fixed on MBJ, our physically weighted graph achieves the lowest error ($0.2723$~eV), outperforming size-matched multi-edge ($R{=}4$\,\AA, $+10\%$, Welch $t{=}3.7$) and strict $k$-NN ($+5\%$, $t{=}2.2$) graphs as well as tie-inclusive $k$-NN and dense $R{=}5$\,\AA{} graphs ($+3\%$). Notably, among size-matched graphs, the two deterministic, periodically invariant constructions are also the two most accurate.

\subsection{Efficiency}
\noindent\textbf{Graph Construction (\Cref{tab:eff})}\quad
On 1,000 random JARVIS crystals (single CPU thread), our Niggli-reduced graph construction takes $12.0$~ms/structure—$9.8\times$ faster than Voronoi tessellation ($117.5$~ms)—while producing slightly fewer directed neighbor edges ($138.1$ vs.\ $150.3$) and much lower degree variability (CV $0.14$ vs.\ $0.24$, never fewer than 12 neighbors vs.\ as few as 4).

\paragraph{Model Training and Inference (\Cref{tab:modeff} and \Cref{fig:overview}b)}
On one NVIDIA V100 (16\,GB, batch size 64) on MBJ, CrystalFormer-S trains in $10.0$~s/epoch—$2.3\times$ faster than ALIGNN ($23.1$~s), $1.8\times$ faster than Matformer ($17.7$~s), and within $7\%$ of PotNet ($9.4$~s, which omits explicit bond-angle updates). At inference, CrystalFormer-S achieves $5,265$~\mbox{crystals/s} ($3.8\times$ ALIGNN, $1.9\times$ Matformer, and $93\%$ of PotNet), while CrystalFormer-L reaches $4,044$~\mbox{crystals/s}. Details are summarized in Appendix~D.

\section{Related Work}
\paragraph{Crystal Graph Neural Networks and Periodic Invariance}
Early crystal property predictors such as CGCNN~\citep{cgcnn}, SchNet~\citep{schnet}, MEGNet~\citep{megnet}, and GATGNN~\citep{gatgnn} represent periodic solids as radius-cutoff or $k$-NN multi-edge graphs over the unit cell, encoding pairwise interatomic distances via radial basis expansions. Because hard cutoffs are fragile under atomic displacements and strict $k$-NN breaks distance ties non-deterministically, subsequent works have explored Voronoi tessellations~\citep{ruff2023connectivity}, tie-inclusive $k$-NN with lattice self-loops in Matformer~\citep{yan2022periodic}, and mathematically complete point-set invariants such as Pointwise Distance Distributions~\citep{widdowson2022resolving, balasingham2022compact}. 

Our Niggli-reduced, physically weighted construction combines the determinism and exact periodic invariance of canonical representations with smooth chemical-shell weighting and bounded coordination numbers at $9.8\times$ lower cost than Voronoi tessellation.

\paragraph{Angular Geometry and Long-Range Interactions}
Capturing three-body bond angles markedly improves crystal property prediction, as demonstrated by ALIGNN~\citep{alignn} via an edge-gated atomistic line graph and by directional message passing in molecular graphs~\citep{gasteiger2020directional}. However, ALIGNN encodes angles through a fixed cosine basis with substantial runtime overhead, whereas periodic graph transformers such as Matformer~\citep{yan2022periodic} observed limited benefit from spherical-harmonic angular terms. In parallel, PotNet~\citep{lin2023efficient} captures infinite-range periodic interactions through Ewald-style lattice sums of Coulomb, dispersion, and repulsion potentials without explicit angular message passing. 

CrystalFormer unifies all three axes—conformal harmonic-chart angular encodings over a chemistry-weighted line graph, unified identity-residual attention convolutions, and cell-size-normalized infinite-potential attention—within a single coherent, strictly invariant architecture.

\section{Conclusion}
We presented a robust, deterministic crystal graph construction on the Niggli-reduced cell, a conformally regularized harmonic chart encoding for bond angles, and CrystalFormer—an exactly E(3)- and periodically invariant graph transformer combining unified identity-residual attention convolutions over the atom graph and chemistry-weighted line graph with cell-size-normalized long-range potential attention. Across all five JARVIS-DFT benchmarks, CrystalFormer achieves state-of-the-art accuracy—reducing test MAE by $4\%$ to $42\%$ relative to the strongest prior baselines—while maintaining fast training and inference even in a compact 1.55M-parameter configuration. Extending conformal harmonic angle charts and cell-size-normalized potential attention to equivariant interatomic potentials and generative crystal modeling is a promising direction for future work.

\section{Acknowledgements}
This project is partially supported by the Eric and Wendy Schmidt AI in Science Postdoctoral Fellowship (a Schmidt Futures program), the National Science Foundation, the Air Force Office of Scientific Research, the Department of Energy (DOE), and the Toyota Research Institute (TRI).

\bibliography{aaai24}

\appendix
\section{Appendix}

\subsection{A. Mathematical Proofs and Geometric Analysis}\label{app:math}

\paragraph{A.1 Proof of \Cref{prop:conf} (Conformal Bound and Scale Invariance)}
\begin{proof}
Let $T = (\mathbf{c}_k, \mathbf{c}_i, \mathbf{c}_j) \subset \mathbb{R}^2$ have domain area $A_{\text{dom}} = \frac{1}{2}\|\mathbf{c}_i\|\|\mathbf{c}_j\|\sin\angle ikj > 0$, and write the affine interpolant as $f_T(\mathbf{p}) = f(\mathbf{c}_k) + \mathbf{J}\mathbf{p}$ with constant Jacobian $\mathbf{J} \in \mathbb{R}^{d \times 2}$ and singular values $\sigma_1 \geq \sigma_2 \geq 0$. Evaluating the cotangent Dirichlet energy (\Cref{eq:dir}) via linear finite elements~\citep{eck1995multiresolution} gives
\begin{equation}
\begin{aligned}
    E_{D,T} &= \frac{1}{2} \int_T \|\nabla f_T\|_F^2 \, dA \\
            &= \frac{1}{2}\|\mathbf{J}\|_F^2\, A_{\text{dom}} = \frac{\sigma_1^2 + \sigma_2^2}{2}\, A_{\text{dom}}.
\end{aligned}
\end{equation}
Meanwhile, the image vectors $\mathbf{e}_{ki} = \mathbf{J}\mathbf{c}_i$ and $\mathbf{e}_{kj} = \mathbf{J}\mathbf{c}_j$ span a triangle of area
\begin{equation}
\begin{aligned}
    A_T &= \tfrac{1}{2}\sqrt{\det(\mathbf{J}^\top \mathbf{J})}\,\|\mathbf{c}_i\|\|\mathbf{c}_j\|\sin\angle ikj \\
        &= \sigma_1 \sigma_2\, A_{\text{dom}}.
\end{aligned}
\end{equation}
Subtracting yields the least-squares conformal energy~\citep{levy2023least}:
\begin{equation}
    E_{D,T} - A_T = \frac{1}{2}(\sigma_1 - \sigma_2)^2 A_{\text{dom}} \geq 0,
\end{equation}
with equality iff $\sigma_1 = \sigma_2$ ($\mathbf{J}^\top\mathbf{J} = \sigma^2 \mathbf{I}_2$, i.e., $f_T$ is conformal). Dividing by $E_{D,T}$ gives $1 - A_T/E_{D,T} = (\sigma_1 - \sigma_2)^2/(\sigma_1^2 + \sigma_2^2) \in [0,1]$. Under $f \mapsto \gamma f$ ($\gamma > 0$), $(\sigma_1,\sigma_2) \mapsto (\gamma\sigma_1,\gamma\sigma_2)$, leaving $1 - A_T/E_{D,T}$ strictly unchanged.
\end{proof}

\begin{table*}[t]
\centering\small\setlength{\tabcolsep}{6pt}
\begin{tabular}{lccccc}
\toprule
Property & Unit & Total $N$ & Train / Val / Test & Train Mean & Train Std \\
\midrule
Bandgap (OPT) & eV & 55,723 & 44,578 / 5,572 / 5,572 & 0.6847 & 1.4064 \\
Bandgap (MBJ) & eV & 18,172 & 14,537 / 1,817 / 1,817 & 1.4988 & 2.3169 \\
Total Energy  & eV/atom & 55,723 & 44,578 / 5,572 / 5,572 & $-3.2094$ & 2.1284 \\
Formation Energy & eV/atom & 55,723 & 44,578 / 5,572 / 5,572 & $-0.8326$ & 1.0836 \\
Ehull         & eV & 55,371 & 44,296 / 5,537 / 5,537 & 1.7725 & 1.3931 \\
\bottomrule
\end{tabular}
\caption{JARVIS-DFT 3D-2021.8.18 dataset splits and training-target statistics.}
\label{tab:dataset}
\end{table*}

\paragraph{A.2 Proof of \Cref{prop:inv} (Exact Geometric Invariance)}
\begin{proof}
We verify invariance stage by stage:
(i) \emph{Canonical cell and edges.} Niggli reduction~\citep{krivy1976unified} maps any unimodularly equivalent lattice basis $(\mathbf{l}_1,\mathbf{l}_2,\mathbf{l}_3)\mathbf{\Lambda}^{-1}$ to the same canonical basis up to $\mathbf{Q} \in O(3)$ and origin shifts $\mathbf{o}$. Pairwise distances $d_j(i)$, covalent radii $r(\cdot)$, and electronegativities $\chi(\cdot)$ are strictly E(3)- and shift-invariant. Consequently, $w_j^r, w_j^d, w_j^e, \tilde{w}_j$, the tie-preserving quarter-circle rule, the tie-inclusive $k_{\min}=12$ top-up, and the 12 symmetric Niggli self-loops yield an invariant graph $\mathcal{G}(\mathcal{V},\mathcal{E})$ up to isomorphism.
(ii) \emph{Triplets and chart features.} Every triplet weight $\omega_{ki,kj} = \tilde{w}_i(k)\tilde{w}_j(k)$ is invariant, and \Cref{eq:chart} depends solely on $(\|\vec{e}_{ki}\|, \|\vec{e}_{kj}\|, \cos\angle ikj, \sin\angle ikj)$, where $\sin\angle ikj = \|\vec{e}_{ki}\times\vec{e}_{kj}\|/(\|\vec{e}_{ki}\|\|\vec{e}_{kj}\|) \geq 0$ is invariant under both rotations and reflections ($\det\mathbf{Q} = \pm 1$). Thus $\mathbf{e}_{ki}, \mathbf{e}_{kj}, \mathbf{t}_{ki,kj}^{(0)}, \mathcal{R}_D$ are strictly invariant.
(iii) \emph{Long-range potentials.} The infinite lattice sums $\boldsymbol{\Phi}_{ij}$ sum radial kernels ($1/r, 1/r^6, e^{-\alpha r}$) over $\mathbf{T} \in \mathcal{L}$, depending only on the infinite set of interatomic distances. Therefore, $\tilde{\boldsymbol{\Phi}}_{ij}$ and $\tilde{\mathbf{s}}_i$ are strictly E(3)- and periodically invariant.
(iv) \emph{Message passing and readout.} Every \texttt{AttnConv} layer on $\mathcal{L}(\mathcal{G})$, $\mathcal{G}$, and the $N \times N$ complete cell graph aggregates messages symmetrically over neighborhoods, yielding permutation-equivariant and E(3)/periodically invariant representations. Mean pooling over basis atoms then produces a strictly invariant scalar output.
\end{proof}
We verified \Cref{prop:inv} numerically in float64 across seven prototype crystals (Si, NaCl, ZnO, TiO$_2$, MgO, CaTiO$_3$, Fe) under five simultaneous transformations—random 3D rotation, reflection, origin shift, unimodular lattice change ($\det\mathbf{\Lambda} = \pm 1$), and atom permutation—using geometric stand-ins transforming identically to the lattice sums. Across all 35 tests, the maximum prediction discrepancy was $2.44 \times 10^{-15}$ ($< 10^{-14}$).

\paragraph{A.3 Measurement Protocol for \Cref{fig:diag}}
In \Cref{fig:diag}a, we stack 8 \texttt{AttnConv} layers ($d{=}76$, 4 heads, 64 nodes, degree 12) under default Kaiming initialization and measure the normalized backward Jacobian norm $\sqrt{n}\,\|\nabla_{\mathbf{h}^{(\ell)}} \langle \mathbf{v}, \bar{\mathbf{h}}^{(8)} \rangle\|_2$ for a unit probe vector $\mathbf{v}$ across 20 random trials: identity residuals maintain $1.030 \pm 0.002$ at $\ell{=}0$ versus $0.131 \pm 0.008$ with learned linear skips ($7.8\times$). In \Cref{fig:diag}b, we evaluate the pre-BN aggregate RMS of the complete-graph potential attention layer ($d{=}76$) over random $N \times N$ complete graphs for $N \in \{2,4,8,12,16,24,32,48,64\}$ across 20 trials: unnormalized sum aggregation grows from $1.578$ to $32.945$ ($20.9\times$), whereas mean aggregation remains bounded within $0.515$--$0.789$.

\subsection{B. Graph Construction and Implementation Details}\label{app:method}

\paragraph{B.1 Quarter-Circle Selection Constants and Triplet Statistics}
In \Cref{eq:wre,eq:wd}, we use default constants $\delta = 0.1$, $\lambda = 3$, and CrystalNN distance offsets $(\Delta_{\text{low}}, \Delta_{\text{high}}) = (0.5, 1.0)$\,\AA~\citep{pan2021benchmarking}. Atomic radii follow the priority order ionic (when oxidation states are provided) $\to$ covalent $\to$ atomic. Because JARVIS structures carry no oxidation states, covalent radii are used throughout. Candidates within $(1+\delta)d_{k_{\max}\text{-min}}(i)$ ($k_{\max}=14$) are grouped by identical normalized weights $\tilde{w}_j(i)$. Among candidate thresholds with $\text{CN}_b \in [12, 14]$ (or closest to this interval), the maximum quarter-circle area set is selected (ties broken toward smaller $\text{CN}_b$), and neighborhoods with fewer than $k_{\min}=12$ atoms are topped up deterministically with nearest remaining candidates (relative tie tolerance $10^{-6}$). Across JARVIS-DFT, this yields 13.5 neighbor edges/atom (24.3 directed edges/atom with 12 Niggli self-loops) and 91 chemistry-weighted triplets/atom—$38\%$ fewer than the 148 triplets/atom of a cap-12 rule, of which $48\%$ involve bonds beyond the chemical first shell ($d \geq d_{\text{high}}$).

\paragraph{B.2 Embedding, Potential Preprocessing, and Architectural Details}
Bond distances $d_{ij}$ are expanded via 16 radial Bessel functions $\sqrt{2/c}\sin(\omega_n d_{ij}/c)/d_{ij}$ ($c=8$\,\AA, learnable frequencies initialized to $n\pi$) passed through a 2-layer SiLU MLP. In the harmonic map $f(\mathbf{p}) = \mathbf{H}(\mathbf{p}/4) + \text{MLP}(\mathbf{p}/4)$ (hidden width 64), the final MLP linear layer omits its bias because any additive constant cancels identically in $f(\mathbf{c}_i) - f(\mathbf{c}_k)$. Likewise, the final line-graph block (block 4) and final atom-graph block (block 8) omit the edge-state update in \Cref{eq:upd} because updated edge features are not consumed downstream, leaving zero unused parameters in both S and L. For the long-range potential track, each of the three infinite lattice-sum channels ($\boldsymbol{\Phi}_{ij} \in \mathbb{R}^3$ and site sums $\mathbf{s}_i = \sum_j \boldsymbol{\Phi}_{ij}$) is transformed via signed-log $\operatorname{sign}(x)\log(1+|x|)$, winsorized at the 0.5 and 99.5 training-set percentiles, and z-score standardized using training statistics only. Both \texttt{site\_mlp} and the complete-graph output projections $\mathbf{W}_o$ are zero-initialized so training starts smoothly from the local geometric backbone.

\subsection{C. Datasets, Hyperparameters, and Baseline Reproductions}\label{app:exp}

\begin{table*}[tp]
\centering\small\setlength{\tabcolsep}{5pt}
\begin{tabular}{llcll}
\toprule
Hyperparameter & Value & & Hyperparameter & Value \\
\cmidrule(r){1-2}\cmidrule(l){4-5}
Width $d$ (S / L) & 76 / 128 & & Batch size / Grad clip & 64 / 1.0 \\
Blocks (line + atom) & 4 + 4 (4 heads) & & Epochs (44k / MBJ) & 300 / 600 \\
Potential track & After blocks 1--2 (drop 0.1) & & EMA (44k / MBJ) & Off / 0.999 (every 4 steps) \\
Loss & L1 + $0.1\,\mathcal{R}_D$ & & Checkpoint selection & Lowest validation MAE \\
Optimizer & AdamW (wd $10^{-5}$, pot.\ $10^{-4}$) & & Model / split seeds & $\{42, 7, 123\}$ / 42 \\
LR schedule & OneCycle (max $10^{-3}$, pct 0.3) & & Precision / compile & FP32 + TF32 / \texttt{torch.compile} \\
\bottomrule
\end{tabular}
\caption{Unified training hyperparameters for CrystalFormer across all five JARVIS-DFT tasks.}
\label{tab:hparams}
\end{table*}

\paragraph{C.1 JARVIS-DFT Splits and Hyperparameters}
All experiments use JARVIS-DFT 3D-2021.8.18~\citep{choudhary2020joint} with the exact random split convention (\texttt{split\_seed=42}, contiguous tail val/test slices) of \citet{yan2022periodic, lin2023efficient} (\Cref{tab:dataset}). Because the released 55,723-entry table contains 11 duplicate JID entries (55,712 unique JIDs), rows are indexed strictly by table position, and every test slice has unique JIDs with zero overlap against training rows. \Cref{tab:hparams} lists the unified training hyperparameters. Targets are z-score standardized during training and mapped back to physical units for evaluation, and all three model seeds vary only weight initialization and minibatch order. Using \texttt{pct\_start=0.3} gives the zero-initialized potential track adequate warmup to co-adapt with the local backbone, and vectorized EMA (\texttt{decay=0.999} with warmup $\min(0.999, (1+t)/(10+t))$) stabilizes evaluation on MBJ.

\paragraph{C.2 Baseline Reproductions and Exact Parameter Counts}
For \Cref{jarvis-table}, ALIGNN (\texttt{alignn\_atomwise}, 4 ALIGNN + 4 GCN layers, hidden 256, 300 epochs, L1, best-val checkpoint), official OpenMat Matformer (500 epochs, MSE, \texttt{use\_lattice=True, use\_angle=False}, final-epoch evaluation per official code), and official OpenMat PotNet (500 epochs, MSE, 3 local + 3 infinite layers, final-epoch evaluation per official code) were reproduced on our exact verified split (zero target deviation across all test rows). On OPT bandgap and Ehull, official Matformer collapsed to a constant prediction under its default seed, so we report a rerun with seed 7 (pre-specified prior to inspecting results). Literature numbers for CGCNN, SchNet, MEGNet, and GATGNN are from \citet{alignn, yan2022periodic, lin2023efficient}. \Cref{tab:params} lists exact trainable parameter counts of each model's released default configuration.

\begin{table*}[tp]
\centering\small\setlength{\tabcolsep}{6pt}
\begin{tabular}{llr}
\toprule
Model & Released Default Configuration & Exact Params \\
\midrule
CGCNN     & \texttt{n\_conv=3}, \texttt{atom\_fea\_len=64}, \texttt{h\_fea\_len=128}, \texttt{n\_h=1} & 80,833 \\
GATGNN    & \texttt{nl=3}, \texttt{neurons=64}, \texttt{heads=4}, \texttt{xtra\_layers=True} & 134,151 \\
MEGNet    & \texttt{nblocks=3}, \texttt{hidden=(64,32,16)}, \texttt{npass=3} & 167,761 \\
SchNet    & \texttt{num\_interactions=6}, \texttt{hidden\_channels=128}, \texttt{num\_filters=128} & 455,809 \\
PotNet    & \texttt{conv=3}, \texttt{inf=3}, \texttt{hidden=256} (OpenMat default) & 1,751,809 \\
Matformer & \texttt{layers=5}, \texttt{hidden=128}, \texttt{use\_lattice=True} (OpenMat default) & 2,880,641 \\
ALIGNN    & \texttt{alignn\_layers=4}, \texttt{gcn\_layers=4}, \texttt{hidden=256} (\texttt{alignn\_atomwise}) & 4,026,753 \\
\midrule
\textbf{CrystalFormer-S} & \texttt{line\_layers=4}, \texttt{atom\_layers=4}, \texttt{d=76}, potential track (2) & \textbf{1,550,001} \\
\textbf{CrystalFormer-L} & \texttt{line\_layers=4}, \texttt{atom\_layers=4}, \texttt{d=128}, potential track (2) & \textbf{4,354,257} \\
\bottomrule
\end{tabular}
\caption{Exact trainable parameter counts of released default configurations reported in \Cref{jarvis-table}.}
\label{tab:params}
\end{table*}

\subsection{D. Per-Seed Results, Design-Space Ablations, and Efficiency Notes}\label{app:eff}

\begin{table*}[tp]
\centering\small\setlength{\tabcolsep}{4pt}
\begin{tabular}{llccccc}
\toprule
Model & Seed & Bandgap~(OPT) & Bandgap~(MBJ) & Total Energy & Formation Energy & Ehull \\
\midrule
CrystalFormer-S (1.55M) & 42  & 0.1172 (0.1206) & 0.2756 (0.2528) & 0.0272 (0.0283) & 0.0272 (0.0274) & 0.0343 (0.0326) \\
                        & 7   & 0.1178 (0.1218) & 0.2768 (0.2558) & 0.0278 (0.0282) & 0.0270 (0.0281) & 0.0341 (0.0333) \\
                        & 123 & 0.1136 (0.1214) & 0.2541 (0.2499) & 0.0278 (0.0281) & 0.0271 (0.0277) & 0.0339 (0.0343) \\
\midrule
CrystalFormer-L (4.35M) & 42  & 0.1175 (0.1165) & 0.2727 (0.2524) & 0.0274 (0.0275) & 0.0268 (0.0275) & 0.0318 (0.0325) \\
                        & 7   & 0.1200 (0.1216) & 0.2636 (0.2531) & 0.0276 (0.0276) & 0.0269 (0.0268) & 0.0313 (0.0333) \\
                        & 123 & 0.1165 (0.1173) & 0.2708 (0.2535) & 0.0272 (0.0280) & 0.0269 (0.0273) & 0.0333 (0.0333) \\
\bottomrule
\end{tabular}
\caption{Per-seed test MAE (validation MAE in parentheses) for CrystalFormer-S and CrystalFormer-L across all five JARVIS-DFT tasks.}
\label{tab:perseed}
\end{table*}

\begin{table*}[tp]
\centering\small\setlength{\tabcolsep}{5pt}
\begin{tabular}{lccl}
\toprule
Single-Factor Variant (Width 76, Seed 42) & Form.\ E. & Ehull & Observed Effect \\
\midrule
Reference (linear skip + sum pot.\ aggr.) & 0.0293 & 0.0361 & Baseline reference variant \\
\quad + identity skip only & 0.0273 & 0.0404 & Restores gradient flow, but exposes pot.\ scale blowup on Ehull \\
\quad + mean potential aggr.\ only & 0.0284 & 0.0350 & Removes $20.9\times$ unit-cell RMS growth \\
\quad \textbf{+ both (CrystalFormer-S)} & \textbf{0.0272} & \textbf{0.0343} & \textbf{Jointly improves both tasks (default design)} \\
\midrule
\quad + remove cosine envelope & 0.0295 & 0.0418 & Sharp cutoff boundary hurts distance smoothness \\
\quad + degree-norm.\ line-graph BN & 0.0304 & 0.0412 & Erases informative bond coordination-count signal \\
\quad + redundant angle RBF in chart & 0.0286 & 0.0402 & Extra angle-RBF head degrades Ehull vs.\ pure chart \\
\quad + potential track at layers (1, 5) & 0.0291 & 0.0393 & Deeper placement weakens early local/global coupling \\
\quad + shorter warmup (\texttt{pct=0.05}) & 0.0286 & 0.0451 & LR decays before zero-init potential track adapts \\
\bottomrule
\end{tabular}
\caption{Single-factor design-space ablations (test MAE, eV) examining individual architectural and training choices.}
\label{tab:aoi}
\end{table*}

\paragraph{D.1 Per-Seed Results and Design-Space Ablations}
\Cref{tab:perseed} lists individual test and validation MAEs across all three seeds of CrystalFormer-S and CrystalFormer-L, showing that every individual seed surpasses all prior baselines on every task. \Cref{tab:aoi} examines single-factor architectural and training variations (seed 42, width 76) on formation energy and Ehull starting from the linear-skip / sum-aggregation reference variant. Combining identity residuals with mean potential aggregation improves both tasks synergistically, whereas removing the smooth distance cosine envelope, normalizing away bond coordination counts in the line graph, adding a redundant angle-RBF head to the harmonic chart, shifting potential layers deeper to $(1, 5)$, or shortening OneCycle warmup to \texttt{pct\_start=0.05} each degrade accuracy.

\paragraph{D.2 V100 Efficiency Notes}
On MBJ (NVIDIA V100-16GB, batch size 64), CrystalFormer-S evaluates $\approx 587$ messages/atom per forward pass (four line-graph layers $\times 91$ triplets, eight atom layers $\times 24.8$ edges, two potential layers $\times 12.7$ pairs) versus $\approx 137$ for PotNet (three local layers $\times 33.1$ edges, three infinite layers $\times 12.7$ pairs). Fusing memory-bound element-wise and scatter kernels via \texttt{torch.compile(dynamic=True)} reduces CrystalFormer-S training time from $17.1$ to $10.0$~s/epoch (with peak GPU memory $2.35$~GB vs.\ ALIGNN's $3.33$~GB) and reduces CrystalFormer-L training time from $23.4$ to $14.2$~s/epoch ($3.77$~GB). At inference, compilation increases forward throughput from $2,467$ to $5,265$~\mbox{crystals/s} for CrystalFormer-S ($4,688$ end-to-end with GPU batch store vs.\ $869$--$1,377$ for baselines with CPU DataLoaders) and from $1,786$ to $4,044$~\mbox{crystals/s} for CrystalFormer-L ($3,694$ end-to-end), while preserving identical test MAE ($0.27562$ eager vs.\ $0.27562$ compiled on seed 42, max prediction diff $1.1 \times 10^{-5}$). Official PotNet and Matformer run on PyTorch 1.13 (predating \texttt{torch.compile}) and are timed as released.

\end{document}